\documentclass[11pt]{article}
\usepackage[margin=1in]{geometry}
\usepackage{amsmath,amssymb,amsthm,mathtools}
\usepackage{booktabs,multirow,array}
\usepackage[ruled,vlined,linesnumbered]{algorithm2e}
\usepackage{graphicx,xcolor}
\usepackage[authoryear,round]{natbib}
\usepackage[colorlinks=true,linkcolor=blue!50!black,citecolor=blue!50!black,urlcolor=blue!50!black]{hyperref}
\usepackage{enumitem}
\setlist{nosep,leftmargin=*}

\newtheorem{theorem}{Theorem}
\newtheorem{proposition}[theorem]{Proposition}
\newtheorem{lemma}[theorem]{Lemma}

\theoremstyle{definition}

\newtheorem{remark}[theorem]{Remark}

\newcommand{\X}{\mathcal{X}}
\newcommand{\D}{\mathcal{D}}

\newcommand{\dH}{d_{\mathrm{H}}}


\DeclareMathOperator*{\argmax}{arg\,max}
\DeclareMathOperator*{\argmin}{arg\,min}
\DeclareMathOperator{\tr}{tr}

\title{Exact Evaluation and Optimization of the $G$-Criterion for Categorical Experimental Design: An Integer Programming Approach}
\author{Pouya Ahadi\thanks{H.\ Milton Stewart School of Industrial and Systems Engineering, Georgia Institute of Technology, Atlanta, GA 30332, USA. Corresponding authors: \texttt{pouya.ahadi@gatech.edu}, \texttt{kamran.paynabar@isye.gatech.edu}.} \and Kamran Paynabar\footnotemark[1]}
\date{}

\begin{document}
\maketitle

\begin{abstract}
Computer experiments with many qualitative factors are usually designed with geometric criteria, such as the smallest pairwise Hamming distance between runs, because the statistical criterion these criteria stand in for has been regarded as too expensive to compute. We study that statistical criterion directly. For a Gaussian process surrogate with the exchangeable categorical kernel, the $G$-criterion of a design is the largest posterior predictive variance over the whole input space, and $G$-optimal design is a min--max integer program whose inner maximization ranges over every point of the space. We give a compact integer programming formulation of the inner maximization whose size grows with the number of runs and factors but not with the size of the space, and a certificate that remains valid under coefficient quantization and solver time limits. With a mixed-integer encoding, it certifies the criterion of ten-run designs on spaces of up to $3.9\times10^8$ points, usually within seconds. The inner program serves as an exact separation oracle for the outer min--max problem. On small spaces, a constraint generation algorithm built on this oracle computes certified $G$-optimal designs. On large spaces, it scores a multi-start exchange heuristic exactly and is paired with a closed-form spectral lower bound. The exact computations answer three practical questions. First, geometric criteria rank designs well but often fail to identify the best one: following the maximin rule gives up a median of 4.9\% of attainable worst-case variance and up to 241\%. Second, the exchange heuristics used in practice can stop far from the optimum; with several restarts, they reach it on most small instances. Third, a high worst-case variance at the starting design does not by itself justify stopping, while the spectral bound does.
\end{abstract}


%==========================================================
\section{Introduction}\label{sec:intro}
%==========================================================

Many simulators take qualitative inputs. A manufacturing simulator may choose among materials, suppliers and process routes; a biological pipeline among discrete protocol options; an engineering code among solver variants. With $d$ such factors, each at $M$ levels, the input space is $\X=[M]^d$. This space reaches $10^6$ to $10^8$ points at modest $d$, while the budget of simulator runs stays in the tens. Choosing which runs to make is a design problem on a large, finite, highly structured set.

The standard surrogate for such simulators is a Gaussian process (GP) with a covariance that depends on the Hamming distance between inputs \citep{qian2008gaussian,zhou2011simple}. What an analyst wants from a design under this surrogate is statistical: small prediction error over the space. A natural formalization is the $G$-criterion, the largest posterior predictive variance over the whole space. In practice, designs are chosen with geometric criteria instead. The maximin criterion maximizes the smallest pairwise Hamming distance among runs (the packing radius), and the minimax criterion minimizes the largest distance from any point of the space to its nearest run (the covering radius). The most developed method of this kind is QuIP \citep{liu2026quip}, which formulates maximin design on $[M]^d$ as an integer program, solves it with coding-theory bounds and warm starts, and proves that maximin designs are asymptotically $D$-optimal as correlations weaken. Classical results make the same connection for minimax designs and the $G$-criterion \citep{johnson1990minimax,tan2013minimax}.

These asymptotic links explain why geometric criteria are used, but they leave open how close geometric designs are to $G$-optimal at the correlation levels met in practice. The question could not be answered so far because evaluating the $G$-criterion of a single design requires a maximization over all $M^d$ points of the space. This paper shows that the maximization can be done exactly with integer programming, and uses that fact to optimize the criterion and to measure what the geometric criteria give up.

\paragraph{Three problems.} It helps to separate three computational problems, which are easy to confuse.
\begin{enumerate}[label=(L\arabic*)]
\item \emph{Pointwise variance.} Given a design $\D$ and a point $x$, compute the posterior variance $\sigma^2(x\mid\D)$. This is a closed-form expression, equation~\eqref{eq:postvar}.
\item \emph{Criterion evaluation.} Given $\D$, compute $G(\D)=\max_{x\in\X}\sigma^2(x\mid\D)$. This is a search over $M^d$ points.
\item \emph{Design optimization.} Choose $\D\subset\X$ with $|\D|=n$ to minimize $G(\D)$. This is a search over $\binom{M^d}{n}$ designs, each of which requires (L2).
\end{enumerate}
QuIP solves the design problem (L3) exactly for a geometric criterion whose evaluation is trivial. We solve the evaluation problem (L2) exactly for the statistical criterion. We solve (L3) exactly on small spaces and heuristically, with exact scoring, on large ones. Neither QuIP nor this paper solves every level exactly for the statistical criterion, and we state the scope of each result where it is made.

\paragraph{Contributions.} The paper is organized around a min--max integer program and the tools needed to solve it.
\begin{enumerate}
\item \emph{A min--max formulation} (Section~\ref{sec:problem}). $G$-optimal design is written as an epigraph program with one constraint per point of $\X$. We explain why it is structurally harder than the maximin program: its constraints number $M^d$ rather than $\binom n2$, and each one is nonconvex in the design.
\item \emph{An exact, compact separation oracle} (Section~\ref{sec:inner}). The inner maximization is an integer program with one-hot variables. Writing the predictive variance as a sum of univariate functions of the pairwise sums $h_i+h_j$ of Hamming distances gives a model with $O(n^2 d)$ variables, independent of $|\X|$. We give two encodings, an element-constraint model and a mixed-integer linear model, and show that the same maximization written as in QuIP's active-learning step \citep[Prop.~4]{liu2026quip} has between $2^d$ and $(M+1)^d$ monomials. A certificate (Lemma~\ref{lem:cert}) bounds $G(\D)$ rigorously under coefficient quantization and remains valid when the solver stops early. The mixed-integer encoding certifies $G$ for every ten-run design we tried, on spaces of up to $3.9\times10^8$ points, where QuIP's formulation cannot be built.
\item \emph{Bounds from the spectrum} (Section~\ref{sec:spectral}). The kernel matrix over $\X$ is a Kronecker power, its spectral mass over Hamming orders is exactly Binomial, and the tail of its spectrum gives a closed-form lower bound on $G(\D)$ for every design with $n$ runs. We show that this bound is the best one obtainable by averaging posterior variance under any weighting of the space.
\item \emph{Algorithms for the outer problem} (Section~\ref{sec:outer}). A constraint generation algorithm, with the inner program as separation oracle and a master problem solved by implicit enumeration with symmetry breaking, returns certified $G$-optimal designs on small spaces. For large spaces we use multi-start coordinate exchange with exact incremental scoring, combined with the spectral bound into a four-step workflow.
\item \emph{A computational study with exact ground truth} (Section~\ref{sec:study}). We compare inner formulations; compute 96 certified $G$-optimal designs and use them to measure the true gaps of exchange heuristics and of the spectral bound; and score 1,350 designs exactly to quantify how well geometric criteria select designs and when design optimization pays.
\end{enumerate}

\paragraph{Related work.}
\emph{Geometric and asymptotic design.} Minimax and maximin distance designs on arbitrary metric spaces are asymptotically $G$- and $D$-optimal as correlations vanish \citep{johnson1990minimax}. For finite design regions, minimax design is a set-covering integer program \citep{tan2013minimax}; clustering-based constructions avoid its cost in high dimension \citep{mak2018minimax}, and the greedy $k$-center rule is the classical 2-approximation for the covering radius \citep{gonzalez1985clustering}. QuIP \citep{liu2026quip} brought integer programming to maximin design on $[M]^d$. Space-filling designs for qualitative and mixed factors \citep{deng2015design} are constructed geometrically or by stratification. Our results are a finite-correlation counterpart to these asymptotic links.

\emph{Minimax prediction variance for GPs.} Sacks and Schiller \citep{sacks1988spatial} compared integrated and maximum mean squared error designs on discrete regions by enumeration and annealing. SATURATE \citep{krause2008robust} minimizes the largest posterior variance over an explicitly listed finite set with bicriteria guarantees, and reports that optimizing average variance does not yield small maximum variance. In both, the maximum is over an enumerated list. In our setting the space is implicit and exponentially large, and evaluating the maximum is itself an integer program.

\emph{Integer programming for GP quantities.} QuIP's sequential phase writes the maximization of posterior variance as an integer program over one-hot variables and solves it with Gurobi \citep[Prop.~4]{liu2026quip}. That program and our inner problem have the same optimal value up to the noise term; our contribution is a formulation whose size does not grow with $|\X|$, together with a certificate. Mixed-integer formulations of GP acquisition functions exist for other input types and kernels: piecewise-linear kernel approximations for continuous inputs \citep{xie2025global}, tree-ensemble kernels \citep{thebelt2022tree}, and neural surrogates \citep{papalexopoulos2022constrained}. Because Hamming distances are integers, our formulation represents the kernel exactly, with no approximation.

\emph{Integer programming for optimal design.} Exact $D$-optimal designs can be computed by mixed-integer second-order cone programming \citep{sagnol2015computing}, and mixed-integer semidefinite programs handle several criteria for factorial models with categorical covariates \citep{duarte2023exact}. Maximum-entropy sampling, which selects a subset of a finite candidate set to maximize the log-determinant of a GP covariance, has a mature branch-and-bound literature \citep{ko1995exact,fampa2022maximum}. These target $D$-, $A$- or $I$-type criteria for explicit candidate lists. We target the $G$-criterion over an implicit space, where even evaluating the criterion is an integer program.

\emph{Semi-infinite programming and safe bounds.} Our outer algorithm is the discrete analogue of Blankenship--Falk discretization for semi-infinite programs \citep{blankenship1976infinitely,hettich1993semi}; its oracle may stop early with a certified gap, as in recent work on inexact separation \citep{oustry2025convex}. Lemma~\ref{lem:cert} plays the role of a safe bound in the sense of \citet{neumaier2004safe}.

\emph{Spectral structure.} The exchangeable kernel is the heat kernel on the Hamming graph \citep{kondor2002diffusion}. Its Kronecker eigenstructure is used in combinatorial Bayesian optimization \citep{oh2019combo,borovitskiy2023isotropic,doumont2025heat}, and its role in regret bounds relates to information gain \citep{vakili2021information,wan2021think}. We use only the explicit form of this structure and credit the eigen-decomposition to that literature.

%==========================================================
\section{Problem formulation}\label{sec:problem}
%==========================================================

\subsection{Model and criterion}

Let $\X=[M]^d=\{0,\dots,M-1\}^d$ and $N=M^d$. For $x,x'\in\X$ the Hamming distance is $\dH(x,x')=\#\{k: x_k\ne x'_k\}$. We model the simulator output as $f\sim\mathrm{GP}(0,\tau^2\gamma_\theta)$ with the exchangeable kernel
\begin{equation}\label{eq:kernel}
\gamma_\theta(x,x')=\exp\{-\theta\,\dH(x,x')\},\qquad \theta>0,
\end{equation}
observed with independent Gaussian noise of variance $\sigma^2$. This is the categorical covariance of \citet{qian2008gaussian} with a common correlation for all factors, and it is the kernel used by QuIP. Throughout we set $\tau^2=1$, so variances are fractions of the prior variance, and report $\sigma^2$ explicitly.

A design is a set $\D=\{x_1,\dots,x_n\}$ of $n$ distinct points of $\X$. Write $\Gamma_\D=[\gamma_\theta(x_i,x_j)]_{i,j}$, $\gamma_\D(x)=[\gamma_\theta(x,x_i)]_i$ and $A=(\Gamma_\D+\sigma^2I)^{-1}$. The posterior predictive variance at $x$ is
\begin{equation}\label{eq:postvar}
\sigma^2(x\mid\D)=1-\gamma_\D(x)^\top A\,\gamma_\D(x),
\end{equation}
and the $G$-criterion is its largest value over the space,
\begin{equation}\label{eq:G}
G(\D)=\max_{x\in\X}\sigma^2(x\mid\D).
\end{equation}
Two facts are used repeatedly. Posterior variance never exceeds the prior, so $G(\D)\le 1$. And $\gamma_\D(x)$ depends on $x$ only through the $n$ integers $h_i(x)=\dH(x,x_i)\in\{0,\dots,d\}$.

The geometric criteria are the packing radius $q(\D)=\min_{i\neq j}\dH(x_i,x_j)$, maximized by maximin designs, and the covering radius $R(\D)=\max_{x\in\X}\min_i\dH(x,x_i)$, minimized by minimax designs. Both depend on $\D$ alone. The $G$-criterion depends on $\theta$ and $\sigma^2$ as well. Consequently no rule based only on $q$ or $R$ can agree with $G$ for every $\theta$. QuIP treats the same $\theta$-independence as a robustness property, so the observation cuts both ways: a geometric design is a reasonable choice when $\theta$ is unknown, and the question is how much it costs when $\theta$ is roughly known.

\subsection{$G$-optimal design as a min--max integer program}

$G$-optimal design is
\begin{equation}\label{eq:P}
G^\ast=\min_{\D\in\binom{\X}{n}} \; \max_{x\in\X}\;\sigma^2(x\mid\D).
\tag{P}
\end{equation}
Introducing an epigraph variable $t$ gives the equivalent program
\begin{equation}\label{eq:Pepi}
\begin{aligned}
\min_{\D,\,t}\quad & t\\
\text{s.t.}\quad & \sigma^2(x\mid\D)\le t\qquad \text{for all } x\in\X,\\
& \D\in\textstyle\binom{\X}{n}.
\end{aligned}
\tag{P-epi}
\end{equation}
To make (P-epi) an integer program in the usual sense, encode each design point by one-hot binaries $y_{ik\ell}\in\{0,1\}$, with $\sum_\ell y_{ik\ell}=1$ meaning that factor $k$ of run $i$ is at level $\ell$. Each constraint of (P-epi) is then a function of all $ndM$ binaries through $A=(\Gamma_\D+\sigma^2I)^{-1}$.

It is useful to compare (P-epi) with QuIP's maximin program, $\max q$ subject to $\dH(x_i,x_j)\ge q$ for $i<j$. That program has $\binom n2$ constraints, each depending on two design points and linear in the products of their one-hot variables. Program (P-epi) has $M^d$ constraints, and each depends on every design point through a matrix inverse, so it is nonconvex in the binaries. The difference is structural. It is the reason we solve the outer problem exactly only on small spaces, and why the inner problem, the most violated constraint of (P-epi) for a fixed $\D$, deserves an exact solver.

For a fixed design, the separation problem of (P-epi) is exactly the evaluation problem (L2):
\begin{equation}\label{eq:sep}
\text{find } x^\ast\in\argmax_{x\in\X}\sigma^2(x\mid\D),\qquad G(\D)=\sigma^2(x^\ast\mid\D).
\tag{SEP}
\end{equation}
If $\sigma^2(x^\ast\mid\D)>t$, the constraint for $x^\ast$ is violated and can be added to a restricted problem. Section~\ref{sec:inner} solves (SEP), Section~\ref{sec:spectral} bounds (P) from below, and Section~\ref{sec:outer} combines them.

%==========================================================
\section{The inner problem as an integer program}\label{sec:inner}
%==========================================================

\subsection{Linear distances and the pair-sum reformulation}

Fix the design $\D$ and encode the free point $x$ by one-hot binaries $z_{k\ell}$, $k\in[d]$, $\ell\in[M]$, with $\sum_\ell z_{k\ell}=1$ for every $k$. The first step, used also by QuIP, is that Hamming distances to fixed points are linear in $z$.

\begin{lemma}[Linear distances]\label{lem:linear}
For a fixed design point $x_i$,
\begin{equation}\label{eq:h}
h_i(z)=\dH(x,x_i)=d-\sum_{k=1}^d z_{k,x_{ik}}.
\end{equation}
\end{lemma}
\begin{proof}
Coordinate $k$ contributes $1$ to the distance unless $x_k=x_{ik}$, which happens exactly when $z_{k,x_{ik}}=1$.
\end{proof}

The objective of (SEP) is to minimize the quadratic form $F(x)=\gamma_\D(x)^\top A\gamma_\D(x)$, since $\sigma^2(x\mid\D)=1-F(x)$. Each entry $\gamma_\theta(x,x_i)=e^{-\theta h_i}$ is a nonlinear function of $h_i$, and $F$ contains products of two such entries. The key observation is that a product of two kernel values is a kernel value of a sum.

\begin{proposition}[Pair-sum reformulation]\label{prop:pairsum}
Let $u(s)=e^{-\theta s}$ and define $c_{ii}=A_{ii}$ and $c_{ij}=2A_{ij}$ for $i<j$. Then for every $x\in\X$,
\begin{equation}\label{eq:pairsum}
F(x)=\sum_{1\le i\le j\le n} c_{ij}\,u\bigl(s_{ij}(x)\bigr),\qquad s_{ij}(x)=h_i(x)+h_j(x).
\end{equation}
Moreover $\dH(x_i,x_j)\le s_{ij}(x)\le 2d$ for every $x$.
\end{proposition}
\begin{proof}
$F(x)=\sum_{i,j}A_{ij}e^{-\theta h_i}e^{-\theta h_j}=\sum_{i,j}A_{ij}e^{-\theta(h_i+h_j)}$, and grouping the symmetric terms gives \eqref{eq:pairsum}. The lower bound on $s_{ij}$ is the triangle inequality $\dH(x_i,x_j)\le \dH(x_i,x)+\dH(x,x_j)$; the upper bound holds because each distance is at most $d$.
\end{proof}

Proposition~\ref{prop:pairsum} turns a nonconvex quadratic function of $n$ nonlinear terms into a weighted sum of $n(n+1)/2$ univariate functions, each evaluated at an integer variable that is linear in $z$ and lies in a known interval of at most $2d+1$ values. A univariate function of a bounded integer variable can be represented exactly in an integer program, so no approximation of the kernel is needed. This is the difference from approaches for continuous inputs, which must approximate the kernel piecewise \citep{xie2025global}.

\begin{remark}[Tighter domains for binary factors]
When $M=2$, a coordinate where $x_i$ and $x_j$ differ contributes exactly $1$ to $s_{ij}$, and a coordinate where they agree contributes $0$ or $2$. Hence $s_{ij}-\dH(x_i,x_j)$ is even and $s_{ij}\le 2d-\dH(x_i,x_j)$. These are valid restrictions of the domain; our experiments use only the general interval of Proposition~\ref{prop:pairsum}.
\end{remark}

\subsection{Two exact encodings}

\paragraph{Element encoding (E1).} Introduce integer variables $h_i$, $s_{ij}$ and $t_{ij}$:
\begin{equation}\label{eq:E1}
\begin{aligned}
\min\quad & \sum_{i\le j}\hat c_{ij}\,t_{ij}\\
\text{s.t.}\quad & \textstyle\sum_{\ell} z_{k\ell}=1, && k\in[d],\\
& h_i=d-\textstyle\sum_k z_{k,x_{ik}}, && i\in[n],\\
& s_{ij}=h_i+h_j,\quad \dH(x_i,x_j)\le s_{ij}\le 2d, && i\le j,\\
& t_{ij}=\hat u[s_{ij}], && i\le j,\\
& z\in\{0,1\}^{d\times M}.
\end{aligned}
\tag{E1}
\end{equation}
Here $t_{ij}=\hat u[s_{ij}]$ is an element (table look-up) constraint, and $\hat c$, $\hat u$ are integer-scaled versions of $c$ and $u$. Constraint programming solvers such as CP-SAT require integer coefficients, which is why scaling enters. The model has $dM$ binaries, $n+n(n+1)$ integer variables and $O(n^2)$ constraints.

\paragraph{Unary encoding (E2).} For each pair, expand $s_{ij}$ over its domain $S_{ij}=\{\dH(x_i,x_j),\dots,2d\}$ with binaries $w_{ij\ell}$, $\ell\in S_{ij}$:
\begin{equation}\label{eq:E2}
\begin{aligned}
\min\quad & \sum_{i\le j}c_{ij}\sum_{\ell\in S_{ij}}u(\ell)\,w_{ij\ell}\\
\text{s.t.}\quad & \textstyle\sum_{\ell} z_{k\ell}=1, && k\in[d],\\
& \textstyle\sum_{\ell\in S_{ij}}w_{ij\ell}=1, && i\le j,\\
& \textstyle\sum_{\ell\in S_{ij}}\ell\,w_{ij\ell}=2d-\sum_k\bigl(z_{k,x_{ik}}+z_{k,x_{jk}}\bigr), && i\le j,\\
& z\in\{0,1\}^{d\times M},\ w\in\{0,1\}.
\end{aligned}
\tag{E2}
\end{equation}
This is the standard unary (multiple-choice) representation of a function of a bounded integer variable \citep{vielma2015mixed}. It is a mixed-integer linear program with real coefficients, so no scaling is needed beyond floating point. It has $dM+\sum_{i\le j}|S_{ij}|\le dM+\tfrac{n(n+1)}2(2d+1)$ binaries and $d+n(n+1)$ constraints. The second and third constraints say that $w_{ij\cdot}$ selects the value of $h_i+h_j$; the objective then reads off $u(h_i+h_j)$ exactly.

\begin{proposition}[Exactness]\label{prop:exact}
Let $\mathrm{OPT}$ be the optimal value of \eqref{eq:E2}, or of \eqref{eq:E1} with $\hat c=c$ and $\hat u=u$. Then $G(\D)=1-\mathrm{OPT}$, and the $x$ encoded by an optimal $z$ maximizes the posterior variance.
\end{proposition}
\begin{proof}
For every $x\in\X$ there is exactly one feasible completion of the model, with $h_i=\dH(x,x_i)$ by Lemma~\ref{lem:linear} and $w_{ij\ell}=1$ exactly for $\ell=s_{ij}(x)$; its objective equals $F(x)$ by Proposition~\ref{prop:pairsum}. Conversely, every feasible $z$ encodes some $x\in\X$. Minimizing $F$ therefore maximizes $\sigma^2(x\mid\D)=1-F(x)$.
\end{proof}

\subsection{Relation to QuIP's active-learning program}

QuIP's sequential phase adds the point of largest posterior variance, $\argmax_x\sigma_n^2(x)$, and writes this step as an integer program over one-hot variables \citep[Prop.~4]{liu2026quip}. The optimal value of that program is $G(\D)$ for the noise-free model, so the inner problem of this paper has been formulated as an integer program before, and we say so plainly. The difference is the size of the formulation. QuIP's objective is written as $\sum_{k\in[M]^d}\xi_k\prod_{l=1}^d I_{lk_l}$, one term of degree $d$ per point of the space, so linearizing it as stated produces a model as large as $\X$ itself. Expanding the product form of the kernel, as in QuIP's appendix, gives instead a multilinear polynomial whose monomials have lower degree but are more numerous. The next proposition counts them; in our experiments we use this form, linearized with one auxiliary variable per monomial.

\begin{proposition}[Size of the multilinear formulation]\label{prop:quipsize}
Write $F(x)$ as a multilinear polynomial in the one-hot variables $z$, using $z_{k\ell}^2=z_{k\ell}$ and $z_{k\ell}z_{k\ell'}=0$ for $\ell\ne\ell'$. Each monomial is indexed by a partial assignment $p\in(\{\ast\}\cup[M])^d$, and the number of monomials $m(\D)$ with nonzero coefficient generically satisfies
\[
2^d\;\le\; m(\D)\;\le\;\min\Bigl\{(M+1)^d,\ \sum_{i\le j}2^{a_{ij}}3^{d-a_{ij}}\Bigr\},
\]
where $a_{ij}$ is the number of factors at which $x_i$ and $x_j$ agree.
\end{proposition}
\begin{proof}
Coordinate $k$ of $\gamma_\theta(x,x_i)\gamma_\theta(x,x_j)$ equals $e^{-2\theta}+(1-e^{-2\theta})z_{k,a}$ if $x_{ik}=x_{jk}=a$, and $e^{-2\theta}+e^{-\theta}(1-e^{-\theta})(z_{k,a}+z_{k,b})$ if $x_{ik}=a\neq b=x_{jk}$. Multiplying over $k$ gives, for the pair $(i,j)$, one monomial per choice of the constant or one of the one or two indicators at each coordinate: $2^{a_{ij}}3^{d-a_{ij}}$ monomials, all indexed by partial assignments, of which there are $(M+1)^d$. For the diagonal pair $(i,i)$ all $2^d$ partial assignments $p$ with $p_k\in\{\ast,x_{ik}\}$ appear with coefficient $A_{ii}\prod_k(\cdot)>0$. Cancellation across pairs is non-generic, so these $2^d$ monomials survive.
\end{proof}

A linear integer program needs one auxiliary variable, and up to $d+1$ constraints, for every monomial of degree two or more. Both forms of QuIP's program therefore grow exponentially in $d$ whatever the number of runs: the degree-$d$ form has $M^d$ terms, and the multilinear form at least $2^d$. In our measurements (Table~\ref{tab:h2h}) the multilinear form is close to its upper bound: for $d=10$, $M=2$ and $n=10$ it has $59{,}036$ monomials for a space of $1{,}024$ points. Formulations \eqref{eq:E1} and \eqref{eq:E2} have $O(n^2d)$ variables. A second difference is noise: QuIP assumes deterministic simulators, while \eqref{eq:E1}--\eqref{eq:E2} accept any $\sigma^2\ge0$ through $A$.

\subsection{A certificate under quantization}

Encoding \eqref{eq:E1} optimizes a scaled integer objective, not $F$ itself. The following lemma converts whatever the solver proves about the scaled objective into a rigorous interval for $G(\D)$. It plays the role of a safe bound in the sense of \citet{neumaier2004safe}.

\begin{lemma}[Certificate]\label{lem:cert}
Let $\hat F(x)=\sum_{i\le j}\hat c_{ij}\hat u(s_{ij}(x))$ with $|\hat u(s)-u(s)|\le\varepsilon_u$ for all $s\in\{0,\dots,2d\}$, and let $\bar u_{ij}=e^{-\theta\dH(x_i,x_j)}$. Define
\[
\delta=\sum_{i\le j}\Bigl(|\hat c_{ij}|\,\varepsilon_u+|\hat c_{ij}-c_{ij}|\,\bar u_{ij}\Bigr).
\]
Then $|\hat F(x)-F(x)|\le\delta$ for every $x\in\X$. If a solver returns a point $x^\dagger$ and a proven lower bound $B\le\min_x\hat F(x)$, then
\begin{equation}\label{eq:certint}
G(\D)\in\Bigl[\sigma^2(x^\dagger\mid\D),\ \min\{1,\ 1-B+\delta\}\Bigr].
\end{equation}
\end{lemma}
\begin{proof}
For each pair, $\hat c\hat u-cu=\hat c(\hat u-u)+(\hat c-c)u$, so $|\hat c_{ij}\hat u(s)-c_{ij}u(s)|\le|\hat c_{ij}|\varepsilon_u+|\hat c_{ij}-c_{ij}|\,u(s)$. By Proposition~\ref{prop:pairsum}, $s_{ij}(x)\ge\dH(x_i,x_j)$, so $u(s_{ij}(x))\le\bar u_{ij}$ for every $x$. Summing over pairs gives the uniform bound. For the interval, $\min_xF\ge\min_x\hat F-\delta\ge B-\delta$, hence $G(\D)=1-\min_xF\le1-B+\delta$; posterior variance is at most $1$; and $x^\dagger\in\X$ gives the lower end, which we evaluate in floating point from \eqref{eq:postvar}.
\end{proof}

Three features matter in practice. The bound uses the solver's proven bound $B$, not its incumbent, so it is valid when the solver stops at a time limit. The lower end is a re-evaluation at the returned point, so the reported value is correct whatever the quantization did to the search. And the coefficients $c_{ij}$ are taken as computed in double precision; the lemma does not account for error in forming $A$. We call $G(\D)$ \emph{certified} when the interval is narrower than $10^{-6}$. For encoding \eqref{eq:E2} the coefficients are not scaled, and the solver's dual bound is a floating-point quantity; we report it as a numerical certificate and check it against enumeration wherever enumeration is possible (Section~\ref{sec:study-inner}).

%==========================================================
\section{Spectral structure and lower bounds}\label{sec:spectral}
%==========================================================

\subsection{The spectrum of the kernel over the whole space}

Let $\Gamma=[\gamma_\theta(x,x')]_{x,x'\in\X}$ be the $N\times N$ kernel matrix over the space. Because the kernel is a product over factors, $\Gamma$ is a Kronecker power, and its eigen-decomposition is known in closed form \citep{kondor2002diffusion,doumont2025heat}. We record the explicit form we use.

\begin{proposition}[Spectrum and Binomial mass]\label{prop:binom}
Let $\lambda_+=1+(M-1)e^{-\theta}$ and $\lambda_-=1-e^{-\theta}$. The eigenvalues of $\Gamma$ are $\lambda_{(j)}=\lambda_+^{d-j}\lambda_-^{j}$ with multiplicity $m_j=\binom dj(M-1)^j$, $j=0,\dots,d$. The share of the trace carried by Hamming order $j$ is Binomial:
\begin{equation}\label{eq:binom}
\frac{m_j\lambda_{(j)}}{N}=\binom dj p^j(1-p)^{d-j},\qquad p=\frac{(M-1)(1-e^{-\theta})}{M}.
\end{equation}
\end{proposition}
\begin{proof}
Ordering $\X$ lexicographically, $\Gamma=B^{\otimes d}$ with $B=(1-e^{-\theta})I_M+e^{-\theta}J_M$, because each disagreeing coordinate contributes a factor $e^{-\theta}$. $B$ has eigenvalue $\lambda_+$ on the constant vector and $\lambda_-$ on its $(M-1)$-dimensional complement. Eigenvalues of a Kronecker product are products of eigenvalues, which gives $\lambda_{(j)}$ with multiplicity $\binom dj(M-1)^j$. Since $\lambda_++(M-1)\lambda_-=M$, dividing by $N=M^d$ gives $\binom dj\bigl((M-1)\lambda_-/M\bigr)^j(\lambda_+/M)^{d-j}$, which is \eqref{eq:binom}.
\end{proof}

The order-$j$ eigenvectors are the characters of the Hamming scheme of weight $j$ \citep{delsarte1973algebraic}, so $j$ indexes interactions of order $j$ among the factors. Equation~\eqref{eq:binom} says the prior places $\mathrm{Binom}(d,p)$ of its variance on interactions of each order. The number of eigen-directions of order $j$ follows $\mathrm{Binom}(d,(M-1)/M)$, with a strictly larger parameter. The gap between the two is what allows small designs to learn anything. We use \eqref{eq:binom} in two ways: as a quick screen of whether a budget can predict accurately at all (Section~\ref{sec:workflow}), and to evaluate the lower bound below in closed form.

\subsection{A lower bound for every design}

\begin{proposition}[Spectral lower bound]\label{prop:Ln}
Let $\lambda_1\ge\dots\ge\lambda_N$ be the eigenvalues of $\Gamma$. For every design with $n$ runs and every $\sigma^2\ge0$,
\begin{equation}\label{eq:Ln}
G(\D)\;\ge\;\frac1N\sum_{x\in\X}\sigma^2(x\mid\D)\;\ge\;L_n:=\frac1N\sum_{i>n}\lambda_i .
\end{equation}
Consequently $G^\ast\ge L_n$, and for a tolerance $\varepsilon\in(0,1)$ and any design $\D_0$,
\begin{equation}\label{eq:stop}
L_n\ge(1-\varepsilon)\,G(\D_0)\quad\Longrightarrow\quad \frac{G(\D_0)-G^\ast}{G(\D_0)}\le\varepsilon .
\end{equation}
\end{proposition}
\begin{proof}
The first inequality holds because a maximum is at least an average. For the second, write the posterior covariance over $\X$ as $\Gamma-P$ with $P=\Gamma_{\X\D}(\Gamma_\D+\sigma^2I)^{-1}\Gamma_{\D\X}$. $P$ is positive semidefinite with rank at most $n$, and $P\preceq\Gamma$ because the posterior covariance is positive semidefinite. By Weyl's monotonicity, $\lambda_i(P)\le\lambda_i(\Gamma)$ for every $i$, and only $n$ eigenvalues of $P$ are nonzero, so $\tr P\le\sum_{i\le n}\lambda_i$. Hence $\sum_x\sigma^2(x\mid\D)=\tr(\Gamma-P)\ge\sum_{i>n}\lambda_i$. The stopping rule follows from $G^\ast\ge L_n\ge(1-\varepsilon)G(\D_0)$.
\end{proof}

By Proposition~\ref{prop:binom}, $L_n$ is computed by removing the $n$ largest eigenvalues, in order of Hamming order $j=0,1,\dots$, taking part of a multiplicity when the cut falls inside a tied group. It costs $O(d)$ operations. The proof gives up accuracy in two places: it replaces a maximum by an average, and it allows the design to remove the $n$ leading eigen-directions, which $n$ point evaluations cannot do in general. The next result shows that the first loss cannot be reduced by reweighting.

\begin{proposition}[Optimality of $L_n$ among averaging bounds]\label{prop:avg}
For a probability vector $\mu$ on $\X$, let $W=\mathrm{diag}(\mu)$ and
\[
\beta_n(\mu)=1-\mathrm{KF}_n\bigl(W^{1/2}\Gamma W^{1/2}\bigr),
\]
where $\mathrm{KF}_n$ is the sum of the $n$ largest eigenvalues. Then $G(\D)\ge\sum_x\mu_x\sigma^2(x\mid\D)\ge\beta_n(\mu)$ for every design with $n$ runs, and $\max_\mu\beta_n(\mu)=\beta_n(\mathrm{uniform})=L_n$.
\end{proposition}
\begin{proof}
As in Proposition~\ref{prop:Ln}, $\sum_x\mu_x\sigma^2(x\mid\D)=1-\tr(WP)$, and $W^{1/2}PW^{1/2}\preceq W^{1/2}\Gamma W^{1/2}$ with rank at most $n$, so $\tr(WP)\le\mathrm{KF}_n(W^{1/2}\Gamma W^{1/2})$. The matrices $W^{1/2}\Gamma W^{1/2}$ and $\Gamma^{1/2}W\Gamma^{1/2}$ have the same nonzero eigenvalues, so $\beta_n(\mu)=1-\mathrm{KF}_n(\Gamma^{1/2}\mathrm{diag}(\mu)\Gamma^{1/2})$. The Ky Fan sum is convex on symmetric matrices \citep{fan1949theorem} and the argument is linear in $\mu$, so $\beta_n$ is concave. The automorphism group of the Hamming graph acts transitively on $\X$ and leaves $\Gamma$ invariant, so $\beta_n(\mu\circ\pi)=\beta_n(\mu)$ for every automorphism $\pi$. Averaging $\mu$ over the group gives the uniform distribution, and by concavity $\beta_n(\mathrm{uniform})\ge\beta_n(\mu)$. Finally $\beta_n(\mathrm{uniform})=1-\frac1N\sum_{i\le n}\lambda_i=L_n$.
\end{proof}

Proposition~\ref{prop:avg} explains why attempts to tighten $L_n$ by concentrating the average on hard regions of the space cannot work: any such weighting gives a weaker bound. A tighter bound must use the fact that a design consists of point evaluations, or the min--max structure of \eqref{eq:P} itself. We also tested a bound of the second kind: every design has covering radius at least the sphere-covering bound $R_0$, so some point lies at distance at least $R_0$ from all runs, and its variance is at least the variance given noise-free observations at every point at that distance, which the association scheme reduces to a $(d-R_0+1)$-dimensional linear system. In all 36 configurations we checked it was below $L_n$, often by an order of magnitude, and we do not use it. Section~\ref{sec:study-exact} measures the remaining gap between $L_n$ and $G^\ast$ exactly.

%==========================================================
\section{Algorithms for the outer problem}\label{sec:outer}
%==========================================================

\subsection{Symmetry}

The automorphism group of the Hamming graph, generated by permutations of factors and permutations of the levels within each factor, preserves $\dH$ and therefore $G$. It acts transitively on $\X$.

\begin{lemma}[Symmetry breaking]\label{lem:sym}
There is a $G$-optimal design that contains the point $0=(0,\dots,0)$.
\end{lemma}
\begin{proof}
Let $\D^\ast$ be optimal and $x_1\in\D^\ast$. Permuting the levels of each factor $k$ by the transposition $(0\ x_{1k})$ maps $x_1$ to $0$ and preserves $G$.
\end{proof}

Lemma~\ref{lem:sym} reduces the number of candidate designs from $\binom Nn$ to $\binom{N-1}{n-1}$, a factor of $N/n$.

\subsection{Exact constraint generation}

Program (P-epi) has one constraint per point of $\X$, but only some of them are needed to pin down the optimum. Constraint generation exploits this. It keeps a working set $S\subset\X$ of points whose constraints are enforced, solves the restricted problem, asks the inner program for the most violated constraint, and repeats. This is the discrete analogue of the Blankenship--Falk method for semi-infinite programs \citep{blankenship1976infinitely}.

For a working set $S$, the restricted master problem is
\begin{equation}\label{eq:master}
\mathrm{LB}(S)=\min_{\D\ni 0,\ |\D|=n}\ m_S(\D),\qquad m_S(\D)=\max_{x\in S}\sigma^2(x\mid\D).
\tag{RMP}
\end{equation}
Because $m_S(\D)\le G(\D)$ for every design, $\mathrm{LB}(S)\le G^\ast$ by Lemma~\ref{lem:sym}. The master is itself a hard combinatorial problem. On small spaces we solve it by implicit enumeration: the value $m_S(\D)$ of every candidate design is stored and updated as $S$ grows, which costs one posterior-variance evaluation per design per new point. Any design with $m_S(\D)\ge\mathrm{UB}$, the best value found so far, is removed permanently, because $m_S$ can only increase as $S$ grows. Algorithm~\ref{alg:cg} states the method.

\begin{algorithm}[t]
\caption{Exact constraint generation for $G$-optimal design}\label{alg:cg}
\KwIn{$d,M,\theta,\sigma^2,n$; an initial design $\D^{\mathrm{inc}}$ (e.g.\ from Algorithm~\ref{alg:workflow})}
$\mathrm{UB}\leftarrow G(\D^{\mathrm{inc}})$; $S\leftarrow\{x^\ast(\D^{\mathrm{inc}})\}$\tcp*{oracle (SEP)}
$\mathcal{C}\leftarrow\{\D\subset\X:0\in\D,\ |\D|=n\}$; $m(\D)\leftarrow0$ for all $\D\in\mathcal C$\;
\Repeat{$\mathrm{UB}-\mathrm{LB}\le\epsilon$}{
  $x\leftarrow$ last point added to $S$;\ $m(\D)\leftarrow\max\{m(\D),\sigma^2(x\mid\D)\}$ for all $\D\in\mathcal C$\;
  $\mathcal C\leftarrow\{\D\in\mathcal C: m(\D)<\mathrm{UB}\}$\tcp*{permanent pruning}
  \lIf{$\mathcal C=\emptyset$}{$\mathrm{LB}\leftarrow\mathrm{UB}$; \textbf{break}}
  $\D_S\leftarrow\argmin_{\D\in\mathcal C}m(\D)$;\ $\mathrm{LB}\leftarrow m(\D_S)$\tcp*{master (RMP)}
  $(x^\ast,G(\D_S))\leftarrow$ solve (SEP) for $\D_S$\tcp*{separation oracle}
  \lIf{$G(\D_S)<\mathrm{UB}$}{$\mathrm{UB}\leftarrow G(\D_S)$, $\D^{\mathrm{inc}}\leftarrow\D_S$}
  $S\leftarrow S\cup\{x^\ast\}$\;
}
\KwOut{$\D^{\mathrm{inc}}$, $G^\ast=\mathrm{UB}$, certificate $\mathrm{LB}$, number of cuts $|S|$}
\end{algorithm}

\begin{proposition}[Correctness and finite termination]\label{prop:cg}
At every iteration of Algorithm~\ref{alg:cg}, $\mathrm{LB}\le G^\ast\le\mathrm{UB}$. The algorithm terminates after at most $N$ iterations with $\mathrm{LB}=\mathrm{UB}=G^\ast$ when $\epsilon=0$.
\end{proposition}
\begin{proof}
$\mathrm{UB}$ is the value of a feasible design. Pruned designs have $G(\D)\ge m(\D)\ge\mathrm{UB}$ and cannot improve on the incumbent, so the minimum of $m$ over the remaining candidates is at most $G^\ast$ whenever an optimal design remains, and equals $\mathrm{UB}=G^\ast$ when all have been pruned. If the oracle returns $x^\ast\in S$, then $G(\D_S)=\sigma^2(x^\ast\mid\D_S)\le m(\D_S)=\mathrm{LB}$, so $\mathrm{UB}\le\mathrm{LB}$ and the algorithm stops. Otherwise $S$ gains a new point of the finite set $\X$.
\end{proof}

The master problem is solved by enumeration here, so Algorithm~\ref{alg:cg} does not escape the combinatorial size of (L3). What it saves is the cost of scoring: each candidate design is evaluated on the working set, typically a few dozen points, rather than on all of $\X$, and most candidates are discarded after a few cuts. This is enough to certify optimal designs for spaces of up to 81 points with $n\le6$, 64 points with $n=7$, and 32 points with $n=8$, in at most six minutes (Section~\ref{sec:study-exact}), which provides ground truth for the heuristics used at scale. Replacing enumeration by branch and bound on partial designs, with node bounds from Proposition~\ref{prop:Ln} applied to the posterior covariance on $S$, is the natural route to larger instances and is left for future work.

\subsection{Heuristic master problems for large spaces}

On large spaces we replace the exact master by local search over designs, and keep the oracle exact. Two neighbourhoods are standard.

\emph{Coordinate exchange} \citep{meyer1995coordinate} changes one factor of one run at a time and accepts the change if $G$ decreases. A coordinate change moves every distance $h_i(x)$, $x\in\X$, by $0$ or $\pm1$, so the $|\X|\times n$ distance matrix can be cached and updated in $O(|\X|)$ per move. The new $G$ is then an exact evaluation by enumeration, or a call to the inner program when $\X$ is too large to enumerate.

\emph{Point exchange} \citep{fedorov1972theory} replaces a whole run by any point of $\X$. Its neighbourhood is larger, $n(N-n)$ moves, and it can jump between designs that coordinate moves cannot connect, but each sweep costs $O(nN)$ evaluations of $G$, so it is practical only for small $N$.

Both are local searches and can stop at local optima. Section~\ref{sec:study-exact} shows that this happens often for single starts and rarely for multiple starts, which is why Algorithm~\ref{alg:workflow} uses restarts.

\subsection{A workflow with certificates}\label{sec:workflow}

Algorithm~\ref{alg:workflow} assembles the pieces into a procedure for practitioners. Each step either computes an exact quantity or carries a guarantee, and the algorithm reports when its guarantees do not settle the question.

\begin{algorithm}[t]
\caption{Worst-case variance design on $[M]^d$}\label{alg:workflow}
\KwIn{$d,M,\theta,\sigma^2,n$; tolerance $\varepsilon$ (default $0.05$)}
\textbf{Screen (advisory).} Compute $D_{\mathrm{eff}}$, the number of eigen-directions, counting whole Hamming orders, that carry 99\% of the trace in \eqref{eq:binom}. If $D_{\mathrm{eff}}\ge100n$, report that the budget is unlikely to predict accurately anywhere, and continue\;
\textbf{Construct.} Build greedy $k$-center designs from a few random seeds and keep the best, $\D_0$\;
\textbf{Evaluate and certify.} Compute $G(\D_0)$ exactly (enumeration, or (SEP) with Lemma~\ref{lem:cert}) and $L_n$ from Proposition~\ref{prop:Ln}. If $L_n\ge(1-\varepsilon)G(\D_0)$, return $\D_0$ with the certificate \eqref{eq:stop}\;
\textbf{Optimize.} Otherwise run coordinate exchange on $G$ with exact scoring, restarted from $\D_0$ and from several random designs; on small spaces add point exchange or Algorithm~\ref{alg:cg}\;
\KwOut{design $\hat\D$, exact $G(\hat\D)$, lower bound $L_n$, and the certified gap $1-L_n/G(\hat\D)$}
\end{algorithm}

Two remarks on scope. Step~1 answers whether the budget can predict accurately in absolute terms, while Step~3 answers whether the design is close to the best attainable with that budget. These are different questions: all five configurations in our study where Step~3 certifies stopping at $\varepsilon=0.05$ are also flagged by Step~1, which is why Step~1 is advisory. And the output always includes a certified optimality gap, $1-L_n/G(\hat\D)$, even when Step~3 does not stop. Section~\ref{sec:study-sat} shows that this gap is valid but usually wide.

%==========================================================
\section{Computational study}\label{sec:study}
%==========================================================

The study has five parts. Section~\ref{sec:study-inner} compares the inner formulations. Section~\ref{sec:study-exact} computes certified $G$-optimal designs on small spaces and uses them to measure heuristics and bounds. Section~\ref{sec:study-heur} compares heuristics at medium scale. Section~\ref{sec:study-proxy} scores 1,350 designs exactly to test geometric criteria. Section~\ref{sec:study-sat} studies when optimization pays and how often the spectral certificate settles it. Unless stated otherwise $\sigma^2=10^{-4}$ and $\tau^2=1$. Runs in Sections~\ref{sec:study-inner}--\ref{sec:study-heur} used two cores, except the large-space runs of Table~\ref{tab:cluster} and six instances of Table~\ref{tab:exact}, which used one node of the Georgia Tech PACE cluster with eight cores and a full Gurobi license.

\subsection{Inner formulations}\label{sec:study-inner}

Table~\ref{tab:h2h} compares encoding \eqref{eq:E1} solved with CP-SAT, encoding \eqref{eq:E2} solved with Gurobi, and QuIP's multilinear program, linearized with one auxiliary variable per monomial and solved with Gurobi, on random designs at $\theta=0.3$. Every returned value agrees with enumeration to $10^{-15}$, including the two CP-SAT runs that stopped at the time limit.

\begin{table}[t]
\centering\small
\caption{Inner problem (SEP): formulation size and time to certify $G(\D)$ (seconds, 60\,s limit, two cores). ``Monomials'': terms of QuIP's multilinear objective. ``Vars'': variables of \eqref{eq:E1}. ``license'': exceeds the size-limited Gurobi license used for this version; full-license runs are pending.}\label{tab:h2h}
\begin{tabular}{rrrrrr rr rr rr}
\toprule
&&&&&& \multicolumn{2}{c}{(E1) CP-SAT} & \multicolumn{2}{c}{(E2) Gurobi} & \multicolumn{2}{c}{QuIP Prop.~4}\\
\cmidrule(lr){7-8}\cmidrule(lr){9-10}\cmidrule(lr){11-12}
$d$ & $M$ & $n$ & $|\X|$ & monomials & vars & time & cert. & time & cert. & time & cert.\\
\midrule
4 & 2 & 5 & 16 & 78 & 43 & 0.07 & yes & 0.02 & yes & 0.00 & yes\\
4 & 2 & 10 & 16 & 81 & 128 & 0.16 & yes & 0.05 & yes & 0.03 & yes\\
6 & 2 & 5 & 64 & 654 & 47 & 0.21 & yes & 0.03 & yes & \multicolumn{2}{c}{full license}\\
6 & 2 & 10 & 64 & 729 & 132 & 1.06 & yes & 0.34 & yes & \multicolumn{2}{c}{full license}\\
6 & 2 & 20 & 64 & 729 & 452 & 11.95 & no & \multicolumn{2}{c}{license} & \multicolumn{2}{c}{full license}\\
8 & 2 & 5 & 256 & 5{,}836 & 51 & 0.13 & yes & 0.03 & yes & \multicolumn{2}{c}{full license}\\
8 & 2 & 10 & 256 & 6{,}520 & 136 & 4.08 & yes & 0.60 & yes & \multicolumn{2}{c}{full license}\\
8 & 2 & 20 & 256 & 6{,}561 & 456 & 28.35 & no & \multicolumn{2}{c}{license} & \multicolumn{2}{c}{full license}\\
10 & 2 & 5 & 1{,}024 & 33{,}032 & 55 & 0.36 & yes & 0.05 & yes & \multicolumn{2}{c}{full license}\\
10 & 2 & 10 & 1{,}024 & 59{,}036 & 140 & 9.69 & yes & 0.66 & yes & \multicolumn{2}{c}{full license}\\
10 & 2 & 20 & 1{,}024 & 59{,}038 & 460 & 49.24 & no & \multicolumn{2}{c}{license} & \multicolumn{2}{c}{full license}\\
4 & 3 & 5 & 81 & 140 & 47 & 0.06 & yes & 0.03 & yes & 0.00 & yes\\
4 & 3 & 10 & 81 & 244 & 132 & 0.58 & yes & 0.29 & yes & 0.02 & yes\\
4 & 3 & 20 & 81 & 256 & 452 & 3.53 & no & 1.28 & yes & 0.08 & yes\\
6 & 3 & 5 & 729 & 1{,}120 & 53 & 0.10 & yes & 0.01 & yes & \multicolumn{2}{c}{full license}\\
6 & 3 & 10 & 729 & 3{,}443 & 138 & 4.49 & yes & 1.05 & yes & \multicolumn{2}{c}{full license}\\
6 & 3 & 20 & 729 & 4{,}020 & 458 & 32.79 & no & 4.21 & yes & \multicolumn{2}{c}{full license}\\
8 & 3 & 5 & 6{,}561 & 19{,}311 & 59 & 0.13 & yes & 0.04 & yes & \multicolumn{2}{c}{full license}\\
8 & 3 & 10 & 6{,}561 & 27{,}633 & 144 & 13.68 & yes & 2.46 & yes & \multicolumn{2}{c}{full license}\\
8 & 3 & 20 & 6{,}561 & 54{,}930 & 464 & 60.01 & no & \multicolumn{2}{c}{license} & \multicolumn{2}{c}{full license}\\
5 & 5 & 5 & 3{,}125 & 436 & 60 & 0.06 & yes & 0.01 & yes & \multicolumn{2}{c}{full license}\\
5 & 5 & 10 & 3{,}125 & 2{,}144 & 145 & 0.87 & yes & 0.40 & yes & \multicolumn{2}{c}{full license}\\
5 & 5 & 20 & 3{,}125 & 4{,}950 & 465 & 60.03 & no & 10.88 & yes & \multicolumn{2}{c}{full license}\\ 
\bottomrule
\end{tabular}
\end{table}

\begin{figure}[t]
\centering
\includegraphics[width=\textwidth]{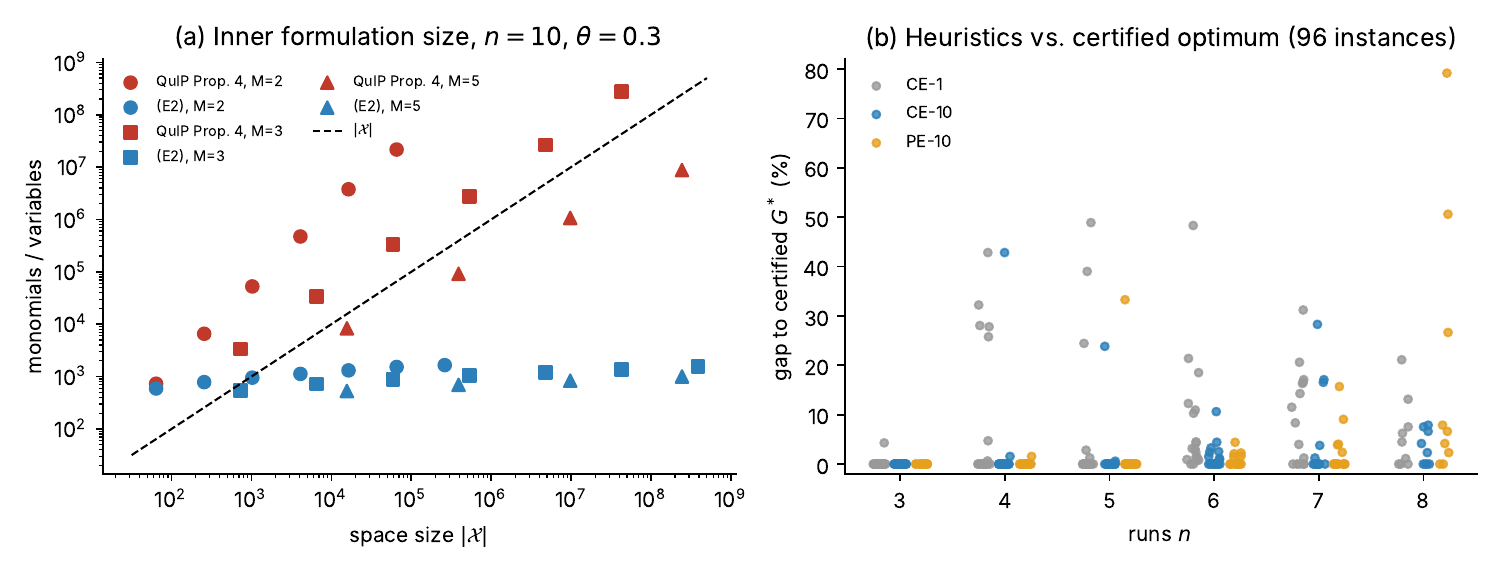}
\caption{(a) Size of the inner problem for $n=10$, $\theta=0.3$: monomials of QuIP's multilinear objective (red, where countable) against variables of encoding \eqref{eq:E2} (blue); the dashed line is $|\X|$. For $M\le3$ the multilinear model is larger than the space it searches; \eqref{eq:E2} stays in the hundreds. (b) Gap of three exchange heuristics to the certified optimum on the 96 instances of Section~\ref{sec:study-exact}; points are jittered horizontally. Single-start exchange from greedy designs (CE-1) misses by up to 49\%; restarts close most gaps.}\label{fig:ip}
\end{figure}

Three findings stand out; Figure~\ref{fig:ip}(a) shows the first.
\begin{itemize}
\item \emph{The multilinear formulation is larger than the space.} Its monomial count is close to the upper bound of Proposition~\ref{prop:quipsize} and exceeds $|\X|$ in every configuration of Table~\ref{tab:h2h} with $d\ge6$ (for $M=5$ it stays below $|\X|$ but still grows exponentially in $d$; Table~\ref{tab:cluster}); at $(d,M,n)=(8,3,10)$ it has $27{,}633$ monomials for $6{,}561$ points. When it fits, Gurobi solves it quickly, but it cannot be built for the spaces that motivate categorical design. Formulations \eqref{eq:E1} and \eqref{eq:E2} have a few hundred variables in these instances and do not depend on $|\X|$.
\item \emph{The mixed-integer encoding certifies further than the element encoding.} Encoding \eqref{eq:E2} certified every instance it was allowed to solve, including $n=20$ at $(d,M)=(4,3)$, $(6,3)$ and $(5,5)$, in at most 11 seconds, and it was 2 to 15 times faster than CP-SAT wherever both certified. CP-SAT on \eqref{eq:E1} did not certify any instance with $n=20$: in five of them it proved optimality of the scaled problem, but the quantization term $\delta$ of Lemma~\ref{lem:cert} left an interval between $1.6\times10^{-6}$ and $1.1\times10^{-5}$, and in two it hit the time limit. The earlier version of this work reported a certified regime of $n\lesssim12$ for CP-SAT; Table~\ref{tab:h2h} shows that this limit belongs to the integer encoding, not to the problem.
\item \emph{Where CP-SAT certifies, it is correct.} On a 46-configuration validation grid with brute-force ground truth on 34 configurations (earlier runs), no CP-SAT certificate was wrong; in an $n$-sweep over the spaces $(d,M)=(6,3),(8,2),(10,5)$ all nine runs with $n\le8$ were certified, two of three at $n=10$ and at $n=12$, and none of 18 with $n\ge14$, with the largest certified interval $4.3\times10^{-7}$. The realized error $|\hat F-F|$ was below the bound $\delta$ by a factor of 4.7 to 27.5.
\end{itemize}

\paragraph{Large spaces.} Table~\ref{tab:cluster} extends the comparison to spaces of up to $3.9\times10^8$ points: $d$ from 6 to 18, $M\in\{2,3,5\}$, $n\in\{10,20,40\}$ and $\theta\in\{0.1,0.3,0.6\}$, 162 instances with a 120-second limit per solve. Designs are uniformly random rows and may repeat a run, which makes $\Gamma_\D$ singular and $A$ badly conditioned; this is deliberate, since it is the case that broke the earlier formulation (Appendix~\ref{app:hazards}). Enumeration provides ground truth for the 135 instances with $|\X|\le2\times10^7$.

\begin{table}[t]
\centering\footnotesize
\caption{Inner problem on large spaces (PACE, eight cores, 120\,s limit). Monomials: QuIP's multilinear objective at $n=20$, $\theta=0.3$ (``--'': too large to count). QuIP b/c: instances where QuIP's program was built and solved (at most $2\times10^6$ monomials) / certified, out of 9. Certified columns count the three values of $\theta$ at each $n$. Last column: median time of (E2) at $n=10$ (seconds).}\label{tab:cluster}
\begin{tabular}{rrrr r rrr rrr r}
\toprule
&&&&& \multicolumn{3}{c}{(E2) Gurobi certified} & \multicolumn{3}{c}{(E1) CP-SAT certified} &\\
\cmidrule(lr){6-8}\cmidrule(lr){9-11}
$d$ & $M$ & $|\X|$ & monomials & QuIP b/c & $n{=}10$ & 20 & 40 & $n{=}10$ & 20 & 40 & time\\
\midrule
6 & 2 & 64 & 729 & 9/9 & 3 & 3 & 3 & 1 & 0 & 0 & 0.2\\
8 & 2 & 256 & 6{,}561 & 9/9 & 3 & 3 & 3 & 2 & 0 & 0 & 0.3\\
6 & 3 & 729 & 3{,}747 & 9/9 & 3 & 3 & 3 & 3 & 0 & 0 & 0.9\\
10 & 2 & 1{,}024 & 58{,}614 & 7/1 & 3 & 3 & 3 & 2 & 1 & 0 & 0.5\\
12 & 2 & 4{,}096 & 527{,}120 & 9/0 & 3 & 3 & 0 & 2 & 1 & 0 & 1.1\\
8 & 3 & 6{,}561 & 56{,}943 & 9/0 & 3 & 3 & 0 & 3 & 1 & 0 & 1.7\\
6 & 5 & 15{,}625 & 19{,}765 & 9/3 & 3 & 3 & 0 & 3 & 1 & 0 & 0.5\\
14 & 2 & 16{,}384 & 4{,}771{,}930 & 0/0 & 3 & 3 & 0 & 2 & 2 & 0 & 1.1\\
10 & 3 & 59{,}049 & 651{,}812 & 8/0 & 3 & 1 & 0 & 3 & 1 & 0 & 1.6\\
16 & 2 & 65{,}536 & -- & 0/0 & 3 & 2 & 0 & 2 & 1 & 0 & 1.4\\
18 & 2 & 262{,}144 & -- & 0/0 & 3 & 1 & 0 & 2 & 1 & 0 & 0.8\\
8 & 5 & 390{,}625 & 275{,}023 & 9/0 & 3 & 2 & 0 & 3 & 1 & 0 & 0.5\\
12 & 3 & 531{,}441 & 7{,}992{,}830 & 0/0 & 3 & 1 & 0 & 3 & 1 & 0 & 2.5\\
14 & 3 & $4.8\times10^{6}$ & 72{,}608{,}572 & 0/0 & 3 & 1 & 0 & 2 & 1 & 0 & 0.8\\
10 & 5 & $9.8\times10^{6}$ & 2{,}697{,}225 & 3/0 & 3 & 1 & 0 & 3 & 1 & 0 & 0.3\\
16 & 3 & $4.3\times10^{7}$ & -- & 0/0 & 3 & 1 & 0 & 2 & 1 & 0 & 3.1\\
12 & 5 & $2.4\times10^{8}$ & 31{,}366{,}086 & 0/0 & 3 & 1 & 0 & 3 & 1 & 0 & 0.3\\
18 & 3 & $3.9\times10^{8}$ & -- & 0/0 & 3 & 1 & 0 & 2 & 1 & 0 & 2.3\\
\midrule
\multicolumn{4}{l}{total (of 54 per $n$)} & 81/31 & 54 & 36 & 12 & 43 & 16 & 0 & 0.8\\ 
\bottomrule
\end{tabular}
\end{table}

\begin{itemize}
\item \emph{Ten-run designs are certified on every space.} Encoding \eqref{eq:E2} certified all 54 instances with $n=10$, on spaces up to $3.9\times10^8$ points, with median time 0.8 seconds and maximum 67 seconds. On the largest spaces where enumeration was run ($4.8\times10^6$ to $9.8\times10^6$ points) enumeration took 5 to 62 seconds, so for ten-run designs the integer program is the faster route from a few million points on, and the only exact route beyond $2\times10^7$.
\item \emph{Larger designs are certified when correlations are strong.} At $n=20$, \eqref{eq:E2} certified 36 of 54 instances: all 18 at $\theta=0.6$, 10 at $\theta=0.3$ and 8 at $\theta=0.1$. At $n=40$ it certified 12 of 54, all on spaces of at most 1,024 points. Uncertified runs still return a valid interval, with median width 0.13.
\item \emph{The mixed-integer encoding dominates the element encoding.} CP-SAT on \eqref{eq:E1} certified 59 instances, none of them with $n=40$, and none that \eqref{eq:E2} failed to certify. In 21 instances, all at $\theta=0.1$ with $d\ge12$, our integer scaling could not fit the coefficient range of $A$ into 64-bit arithmetic and CP-SAT rejected the model. This is the dynamic-range problem of Appendix~\ref{app:hazards} in another form, and it is avoided by \eqref{eq:E2}, which keeps real coefficients.
\item \emph{QuIP's program cannot be built at scale.} It was built in 84 instances ($d\le12$), certified 31 of them, never one that \eqref{eq:E2} did not certify, and in 3 found no feasible point within the limit; where both certified, their times were similar. In the other 78 instances it exceeded our cap of $2\times10^6$ monomials: the 42 we counted had $2.7\times10^6$ to $2.7\times10^8$ monomials, a median of 5.6 times the size of the space, and the other 36 were too large to count.
\item \emph{Accuracy, and a caution about floating-point certificates.} Certified values from CP-SAT and from QuIP's program agree with enumeration to $3\times10^{-12}$. Values certified by \eqref{eq:E2} agree to $5.5\times10^{-8}$, well inside the $10^{-6}$ tolerance, but in 2 of 90 checkable cases Gurobi's dual bound lay below the true value, by $4\times10^{-9}$ and $5.4\times10^{-8}$. A floating-point solver's bound is a numerical, not a rigorous, certificate. For a rigorous one, the bound should be post-processed in the manner of \citet{neumaier2004safe}, or the instance re-solved with \eqref{eq:E1} and Lemma~\ref{lem:cert}.
\end{itemize}

\subsection{Certified $G$-optimal designs on small spaces}\label{sec:study-exact}

We ran Algorithm~\ref{alg:cg} on 32 combinations of $(d,M,n)$ with $|\X|\in\{16,27,32,64,81\}$ and $n$ from 3 to 8, each at $\theta\in\{0.1,0.3,0.6\}$: 96 instances. All 96 were solved to certified optimality, with up to $6.8\times10^7$ candidate designs after symmetry breaking. The 90 smaller instances took at most 88 seconds each on two cores; the six with $n=7$ on 64 points took 3 to 6 minutes on the cluster node. Three further combinations, with $1.4\times10^8$ to $3.0\times10^8$ candidate designs, did not finish within the session and are not reported. With the optimum known, we measured three heuristics against it: coordinate exchange from the best of three greedy $k$-center starts (the procedure of the earlier version of this work), coordinate exchange from ten random starts together with the greedy starts, and point exchange from ten random starts. Table~\ref{tab:exact} reports the results by design size and Figure~\ref{fig:ip}(b) shows every instance.

\begin{table}[t]
\centering\small
\caption{Certified $G$-optimal designs (Algorithm~\ref{alg:cg}). Gaps are relative excess of $G$ over $G^\ast$, in \%. CE-1: coordinate exchange from greedy starts; CE-10: with ten random restarts; PE-10: point exchange, ten restarts; best: better of CE-10 and PE-10. ``opt'': instances where the heuristic found $G^\ast$. Cuts: largest working set $|S|$. Times for $n=7$ include the six cluster runs (eight cores).}\label{tab:exact}
\begin{tabular}{rr rrr r r rr r rr}
\toprule
&& \multicolumn{3}{c}{CE-1} & CE-10 & PE-10 & \multicolumn{2}{c}{best} & & &\\
\cmidrule(lr){3-5}\cmidrule(lr){6-6}\cmidrule(lr){7-7}\cmidrule(lr){8-9}
$n$ & inst. & opt & med. gap & max gap & opt & opt & opt & max gap & $L_n/G^\ast$ & cuts & time (s)\\
\midrule
3 & 18 & 17 & 0.0 & 4.3 & 18 & 18 & 18 & 0.0 & 0.63 & 32 & 0.1\\
4 & 18 & 11 & 0.0 & 42.8 & 16 & 17 & 17 & 1.6 & 0.64 & 37 & 0.2\\
5 & 18 & 13 & 0.0 & 48.9 & 16 & 17 & 18 & 0.0 & 0.58 & 49 & 3.2\\
6 & 18 & 2 & 3.1 & 48.3 & 10 & 12 & 13 & 4.4 & 0.44 & 58 & 87.8\\
7 & 15 & 5 & 8.3 & 31.2 & 10 & 10 & 13 & 15.7 & 0.36 & 49 & 346.9\\
8 & 9 & 3 & 4.5 & 21.1 & 4 & 2 & 5 & 7.9 & 0.40 & 25 & 7.4\\
\midrule
all & 96 & 51 & 0.0 & 48.9 & 74 & 76 & 84 & 15.7 & 0.54 & 58 & 346.9\\ 
\bottomrule
\end{tabular}
\end{table}

\paragraph{Single-start exchange often stops early.} Coordinate exchange from greedy starts found the optimum in 51 of 96 instances. For $n\ge6$ its median gap was 4.2\%, and the largest gap was 48.9\%. The smallest example explains the mechanism. For $(d,M,n)=(4,2,4)$ and $\theta=0.3$ there are 24 optimal designs, all images of $\{0000,0111,1011,1100\}$ under the symmetry group, with $G^\ast=0.342$; every greedy start led coordinate exchange to designs with $G=0.488$ or $0.498$. Reaching the optimum requires changing several coordinates of one run at once, through designs that are worse on the way.

\paragraph{Restarts mostly fix this.} The better of ten-start coordinate exchange and ten-start point exchange found the optimum in 84 of 96 instances, and its largest gap was 15.7\%, at $(d,M,n,\theta)=(6,2,7,0.3)$. Neither neighbourhood dominates: each failed on instances the other solved. This is the evidence behind the restarts in Step~4 of Algorithm~\ref{alg:workflow}. It also means that improvements reported for single-start exchange, including the headroom figures of Section~\ref{sec:study-proxy}, are lower bounds on what optimizing $G$ can return.

\paragraph{The spectral bound is valid but loose.} $L_n/G^\ast$ had median 0.54 and ranged from 0.22 to 0.76. The bound is therefore useful only when $G$ is close to $L_n$ for a cheap design, which happens in large saturated spaces (Section~\ref{sec:study-sat}).

\paragraph{The active set is moderate.} Constraint generation needed at most 58 cuts. For spaces of 64 or 81 points the median working set held 44\% of the points. The saving is in the number of candidate designs that survive pruning, which falls quickly, rather than in the working set itself.

\subsection{Heuristics at medium scale}\label{sec:study-heur}

Beyond the reach of Algorithm~\ref{alg:cg} we compare heuristics against each other, all scored exactly by enumeration. Table~\ref{tab:heur} reports, for spaces of 256 to 2,187 points and $n\in\{10,20\}$, the gap of each method to the best design found by any of them. The methods are the greedy $k$-center construction alone, coordinate exchange from it, ten-start coordinate exchange, time-capped point exchange (settings in the caption), and SATURATE \citep{krause2008robust} with candidate set $\X$ and budget $n$.

\begin{table}[p]
\centering\footnotesize
\caption{Heuristics at medium scale: relative excess of $G$ over the best design found by any method, in \%. ``best'': that design's $G$. Last column: $L_n$ divided by the best $G$. CE-10: ten random starts plus the CE-1 starts; PE: point exchange, five starts of 40\,s on the first nine rows run (all of $(d,M)=(8,2)$, and $(10,2)$ at $(\theta,n)\in\{(0.1,10),(0.1,20),(0.3,10)\}$), three starts of 30\,s for $|\X|\le729$, not run otherwise (``--'').}\label{tab:heur}
\begin{tabular}{rrrr r rrrrr r}
\toprule
$d$ & $M$ & $\theta$ & $n$ & best & greedy & CE-1 & CE-10 & PE & SATURATE & $L_n/\hat G$\\
\midrule
8 & 2 & 0.1 & 10 & 0.155 & 35.9 & 0.8 & 0.0 & 0.9 & 31.3 & 0.33\\
8 & 2 & 0.1 & 20 & 0.050 & 74.2 & 0.0 & 0.0 & 23.5 & 42.0 & 0.68\\
8 & 2 & 0.3 & 10 & 0.576 & 6.3 & 0.0 & 0.0 & 1.3 & 19.7 & 0.47\\
8 & 2 & 0.3 & 20 & 0.321 & 36.8 & 0.0 & 0.0 & 26.3 & 27.7 & 0.62\\
8 & 2 & 0.6 & 10 & 0.898 & 0.0 & 0.0 & 0.0 & 0.9 & 4.5 & 0.62\\
8 & 2 & 0.6 & 20 & 0.706 & 15.4 & 0.0 & 0.0 & 12.0 & 0.4 & 0.64\\
10 & 2 & 0.1 & 10 & 0.270 & 42.5 & 14.3 & 1.8 & 0.0 & 13.0 & 0.41\\
10 & 2 & 0.1 & 20 & 0.115 & 47.6 & 0.0 & 0.0 & 28.6 & 38.6 & 0.57\\
10 & 2 & 0.3 & 10 & 0.746 & 9.7 & 0.7 & 0.7 & 0.0 & 3.6 & 0.56\\
10 & 2 & 0.3 & 20 & 0.617 & 6.2 & 0.0 & 0.0 & -- & 0.0 & 0.53\\
10 & 2 & 0.6 & 10 & 0.968 & 1.5 & 0.5 & 0.0 & -- & 0.3 & 0.74\\
10 & 2 & 0.6 & 20 & 0.921 & 2.4 & 0.0 & 0.0 & -- & 0.1 & 0.69\\
5 & 3 & 0.1 & 10 & 0.140 & 73.6 & 31.5 & 13.9 & 0.0 & 29.1 & 0.43\\
5 & 3 & 0.1 & 20 & 0.069 & 47.5 & 2.2 & 0.0 & 1.7 & 2.8 & 0.41\\
5 & 3 & 0.3 & 10 & 0.538 & 16.7 & 3.0 & 0.0 & 0.5 & 4.0 & 0.46\\
5 & 3 & 0.3 & 20 & 0.369 & 27.6 & 1.5 & 0.0 & 0.3 & 0.2 & 0.46\\
5 & 3 & 0.6 & 10 & 0.852 & 5.1 & 0.2 & 0.0 & 0.0 & 0.0 & 0.60\\
5 & 3 & 0.6 & 20 & 0.728 & 12.8 & 0.8 & 0.0 & 0.8 & 2.3 & 0.55\\
6 & 3 & 0.1 & 10 & 0.245 & 25.7 & 15.5 & 2.6 & 0.0 & 9.6 & 0.49\\
6 & 3 & 0.1 & 20 & 0.114 & 28.8 & 1.3 & 0.0 & 4.7 & 1.4 & 0.40\\
6 & 3 & 0.3 & 10 & 0.668 & 7.5 & 1.8 & 0.0 & 0.9 & 1.1 & 0.57\\
6 & 3 & 0.3 & 20 & 0.511 & 11.2 & 1.5 & 1.4 & 0.0 & 1.6 & 0.50\\
6 & 3 & 0.6 & 10 & 0.928 & 0.2 & 0.1 & 0.1 & 0.3 & 0.0 & 0.71\\
6 & 3 & 0.6 & 20 & 0.853 & 5.0 & 1.4 & 0.0 & 0.2 & 2.2 & 0.64\\
7 & 3 & 0.1 & 10 & 0.325 & 17.0 & 5.3 & 4.4 & -- & 0.0 & 0.54\\
7 & 3 & 0.1 & 20 & 0.164 & 27.0 & 2.0 & 0.0 & -- & 0.9 & 0.39\\
7 & 3 & 0.3 & 10 & 0.767 & 6.9 & 1.7 & 0.0 & -- & 1.0 & 0.63\\
7 & 3 & 0.3 & 20 & 0.624 & 7.6 & 0.0 & 0.0 & -- & 4.5 & 0.53\\
7 & 3 & 0.6 & 10 & 0.968 & 0.9 & 0.0 & 0.0 & -- & 0.3 & 0.79\\
7 & 3 & 0.6 & 20 & 0.926 & 1.3 & 0.0 & 0.0 & -- & 0.7 & 0.71\\
4 & 5 & 0.1 & 10 & 0.223 & 14.4 & 11.4 & 3.4 & 0.0 & 1.6 & 0.61\\
4 & 5 & 0.1 & 20 & 0.094 & 25.3 & 0.0 & 0.0 & 2.6 & 6.5 & 0.32\\
4 & 5 & 0.3 & 10 & 0.611 & 4.8 & 1.0 & 0.0 & 0.0 & 0.0 & 0.61\\
4 & 5 & 0.3 & 20 & 0.436 & 13.0 & 1.4 & 0.0 & 1.6 & 5.2 & 0.43\\
4 & 5 & 0.6 & 10 & 0.883 & 3.2 & 0.0 & 0.0 & 0.5 & 0.9 & 0.70\\
4 & 5 & 0.6 & 20 & 0.787 & 4.3 & 0.0 & 0.0 & 0.0 & 0.5 & 0.57\\ 
\bottomrule
\end{tabular}
\end{table}

Across the 36 configurations, ten-start coordinate exchange found the best design in 27, with a median gap of 0 and a maximum of 13.9\%. In the other nine, point exchange won six times and SATURATE three times, always at $n=10$ except once. The greedy construction alone was a median 12.0\% above the best design (maximum 74.2\%), and coordinate exchange from it a median 0.7\% (maximum 31.5\%), so the restarts again matter more than the starting design. SATURATE was fast (median 0.8 seconds) and close on most configurations (median gap 1.6\%), but missed by up to 42.0\%. Point exchange, which we ran on 27 configurations and under a time cap, had a median gap of 0.5\% and a maximum of 28.6\%. The spectral bound $L_n$ was a median 0.56 of the best $G$ found, consistent with Section~\ref{sec:study-exact}. We conclude that no single heuristic is reliable on its own and that a portfolio, scored exactly, is cheap at these sizes; Algorithm~\ref{alg:workflow} uses multi-start coordinate exchange because it is the only one of the three that scales to spaces that cannot be enumerated into a kernel matrix.

\subsection{Geometric criteria order designs but do not select them}\label{sec:study-proxy}

This part uses the 153-configuration study of the earlier version of this work, whose conclusions are unchanged by the corrections in this version. We scored 1,350 designs exactly by enumeration: a full factorial over $d\in\{4,5,6,8,10,12\}$, $M\in\{2,3,5\}$, $\theta\in\{0.1,0.3,0.6\}$ and $n\in\{10,20,40\}$, less three infeasible and six unaffordable cells, for 135 configurations, plus 18 large-space configurations up to $|\X|=9.8\times10^6$. Each configuration holds ten designs: five random designs, a maximin design, three greedy $k$-center seeds and a minimax design. Packing and covering optimality were certified by the geometric solvers in 39 and 42 of 135 configurations respectively, both in 18, and every qualitative conclusion below holds on that certified subset. All correlations are computed within configurations and then averaged; pooling across configurations reverses the sign of the packing correlation, an instance of Simpson's paradox, because larger $d$ raises both the attainable packing radius and the attainable worst-case variance.

\paragraph{Ordering.} Within configurations the geometric criteria carry real information about $G$: the mean rank correlation of $q$ with $G$ is $-0.656$ (standard error 0.023, negative in 97.6\% of configurations), and of $R$ with $G$ it is $+0.715$ (0.017, positive in all). The packing effect is not a covering effect in disguise: the partial rank correlation of $q$ with $G$ given $R$ is $-0.479$.

\paragraph{Selection.} Ordering is not selection. The $G$-best design has median $q$-rank 3 of 10, but the set of designs tied at the largest $q$ averages 4.27 of 10, with ties in 78\% of configurations. The maximin rule therefore identifies the $G$-best design in 19.1\% of configurations, against a 10\% chance baseline; the minimax rule does so in 22.6\%. Following the maximin rule gives up a median of 4.9\% of attainable worst-case variance (mean 16.5\%, maximum 241\%); following the minimax rule gives up a median of 3.7\% (maximum 66\%). There are 960 pairs of designs with identical $(q,R)$ that differ in $G$ by a median of 1.7\% and up to 200\%, and 6.5\% of pairs in which one design is weakly better on both radii lose on $G$ (23\% on the certified subset).

\paragraph{Headroom.} Coordinate exchange on $G$, restarted from the best geometric design and from random designs, improves on the best of the four constructions in 129 of 135 configurations. The improvement $H$ has median 5.45\% (mean 10.9\%, interquartile range 1.6\% to 13.3\%, maximum 78.9\%). It rises with $n$ (median 2.6\% at $n=10$, 8.9\% at $n=40$) and falls with $\theta$ (13.2\% at $\theta=0.1$, 1.6\% at $\theta=0.6$). Against certified-optimal geometric designs the median is 2.11\%. Among the constructions, greedy $k$-center (best of three seeds) wins 77 configurations, minimax 41 and maximin 17; maximin is the worst of the three in 79\% of configurations, while still beating the average random design in 74\%. By Section~\ref{sec:study-exact}, all headroom figures are lower bounds.

\subsection{When optimization pays, and when the certificate settles it}\label{sec:study-sat}

Let $\D_0$ be the greedy $k$-center start, $s_0=G(\D_0)$ its saturation ratio (with $\tau^2=1$), and $H_0=(G(\D_0)-\hat G)/G(\D_0)$ the improvement found from it, where $\hat G$ is the smallest $G$ found. $H_0$ is a lower bound on the attainable improvement; the exchange hit its time cap in 33 of 153 configurations.

\paragraph{A high starting variance does not justify stopping.} An earlier version of this work stopped when $s_0>0.95$, arguing that the improvement is at most $1-s$. That bound holds for the unknown optimum $s^\ast=G^\ast$, not for the observed $s_0\ge s^\ast$, and it fails in our own data: at $(d,M,n,\theta)=(8,2,10,0.6)$, $G(\D_0)=0.955$ and exchange reached $0.893$, an improvement of 6.46\%. Proposition~\ref{prop:Ln} replaces that rule.

\paragraph{Reach of the certificate.} At $\varepsilon=0.05$, rule \eqref{eq:stop} certifies stopping in 5 of 153 configurations, all at $\theta=0.6$ in spaces of $5.3\times10^5$ to $9.8\times10^6$ points, with certified bounds of 3.4\% to 4.9\% and realized improvements of 0.01\% to 0.04\%. It certifies 12 configurations at $\varepsilon=0.1$, 22 at $0.2$ and 78 at $0.5$. The old rule would have stopped in 28 configurations; 23 of those are not certified, and in at least one of them stopping was wrong. No realized improvement exceeded its certified bound, and no stored design had $G<L_n$. The certified bound $1-L_n/G(\D_0)$ had median 49\%, against a median realized improvement of 6.5\%; their rank correlation was 0.84.

\paragraph{The saturation ratio as an empirical guide.} Although $s_0$ certifies nothing, it predicts the improvement well. Binned over the 153 configurations:
\begin{center}\small
\begin{tabular}{lrrr}
\toprule
$s_0=G(\D_0)$ & configurations & median $H_0$ & max $H_0$\\
\midrule
below 0.5 & 65 & 16.2\% & 81.1\%\\
0.5 to 0.8 & 30 & 7.3\% & 51.8\%\\
0.8 to 0.95 & 30 & 3.0\% & 32.2\%\\
above 0.95 & 28 & 0.40\% & 6.46\%\\
\bottomrule
\end{tabular}
\end{center}
The rank correlation of $s_0$ with $H_0$ is $-0.78$, stronger than that of $\theta$ ($-0.53$), $\log|\X|$ ($-0.57$) or $n$ ($+0.17$). It subsumes $\theta$ (partial correlations $-0.67$ for $s_0$ given $\theta$, $+0.13$ for $\theta$ given $s_0$) and holds within each $\theta$ ($-0.64$, $-0.74$, $-0.82$). The relation is stable across three decades of noise: on a 54-configuration crossing at $\sigma^2\in\{10^{-4},10^{-3},10^{-1}\}$, $\rho(s_0,H_0)$ is $-0.839$, $-0.833$ and $-0.845$, the median $H_0$ for $s_0<0.5$ is 14.7\%, 17.4\% and 14.0\%, and for $s_0>0.95$ it is 0.48\%, 0.52\% and 0.49\%.

\paragraph{Space size is not the variable.} Improvements shrink as $|\X|$ grows, but the correlation range decides whether they vanish. In spaces above $10^6$ points with $\theta\ge0.3$, every configuration had $s_0>0.92$ and $H_0$ at most 1.9\%. At $\theta=0.1$ the same spaces were not saturated ($G\approx0.5$), and direct optimization still returned a median of 6.0\% and up to 12.3\%, both lower bounds. A smooth kernel keeps a space of $10^7$ points learnable at $n=40$, and there the choice of design matters.

%==========================================================
\section{Discussion}\label{sec:discussion}
%==========================================================

\paragraph{What is exact and what is not.} The inner problem (L2) is solved exactly by a formulation whose size does not depend on $|\X|$: for ten-run designs on every space we tried, up to $3.9\times10^8$ points, and for larger designs when correlations are strong or the space is small; elsewhere the solver returns a valid interval. The certificate is rigorous with Lemma~\ref{lem:cert} and numerical with a floating-point solver. The outer problem (L3) is solved exactly on spaces of up to 81 points with $n\le6$, 64 points with $n=7$ and 32 points with $n=8$, and heuristically elsewhere, where every reported $G$ is exact but optimality is certified only through $L_n$, which is loose. Closing the outer gap on large spaces requires a lower bound that uses the point-evaluation structure of designs; Proposition~\ref{prop:avg} shows that averaging arguments alone cannot provide it. Branch and bound for the master problem of Algorithm~\ref{alg:cg}, with node bounds computed on the working set, is the most promising route we see.

\paragraph{Scope.} The results concern the exchangeable kernel with one correlation parameter. Product kernels with a parameter per factor keep Lemma~\ref{lem:linear} but lose the pair-sum structure of Proposition~\ref{prop:pairsum}, since $e^{-\sum_k\theta_k[\cdot]}$ is no longer a function of $h_i+h_j$; a formulation with per-factor distance vectors is possible but larger. The main grid uses $\sigma^2=10^{-4}$, with the saturation relation stable across three decades. Certified geometric baselines exist in 18 of 135 configurations; elsewhere the comparison is against what time-capped geometric solvers deliver, which inflates the headroom (5.45\% against 2.11\% median) while being the comparison a practitioner faces. We measured one criterion. Integrated variance satisfies the same lower bound (the proof of Proposition~\ref{prop:Ln} bounds the average), and we expect it to saturate in the same way.

\paragraph{Practical reading.} For a practitioner the procedure is short. Build a greedy $k$-center design; evaluate its $G$ exactly; compute $L_n$. If the two are within the tolerance, stop with a certificate. Otherwise optimize $G$ directly with restarts, and expect returns that are large when the starting ratio $s_0$ is low and small when it is above 0.95. Geometric designs remain a reasonable default when $\theta$ is unknown. When $\theta$ is roughly known, their ties hide differences in worst-case variance that exact evaluation reveals at little cost.

\paragraph{Sequential design.} QuIP's sequential phase adds one point at a time at the current maximum of posterior variance, which is the oracle (SEP) applied once. Batch-sequential minimization of $G$, with $\theta$ re-estimated between stages, is the natural extension of this paper. Two cautions apply. Adding the maximum-variance point behaves much like a covering rule, so the gain over greedy addition may be small; and in the large-space, small-budget regime where sequential design is most wanted, the saturation relation of Section~\ref{sec:study-sat} limits what any method can achieve.

%==========================================================
\appendix
\section{Two reproducibility hazards}\label{app:hazards}
%==========================================================

Both hazards below produced wrong results silently, with normal-looking output, in earlier versions of our code. Each is a pattern rather than a typo and is likely to recur in other implementations.

\paragraph{A maximin solver that silently returns random designs.} A natural integer programming scheme for maximin designs sweeps a ladder of radii: for a candidate packing radius $q$, solve the feasibility program ``place $n$ points with pairwise distance at least $q$'', and keep the largest feasible $q$. Our implementation started the ladder at the Frankl--Deza bound $q_0$ and walked upward. But $q_0$ is an upper bound. When the instance is hard and the solver cannot prove $q_0$ feasible within its time limit, the first rung fails, the loop exits, and the routine returns its fallback, a random design, without an error. At $n=40$, $d=12$, $M=3$ this returned a design with $q=2$ where $q\ge7$ is achievable, so every comparison against ``maximin'' was a comparison against a random design. The fix walks down from $q_0$ to the first feasible rung and then climbs; with it, 0 of 135 configurations fell back. A search seeded by a bound must start on the side of the bound where failure is conservative.

\paragraph{A quantized program that certifies the wrong optimum.} An earlier version of the inner program tabulated the $n$ kernel values $e^{-\theta h_i}$ separately at integer scale $S$ and formed their products with multiplication constraints. This leaves the quadratic coefficients an integer budget of order $2^{63}/(S^2n^2)$, about 5,700 at $S=10^6$ and $n=40$. Whenever $\Gamma_\D$ is ill-conditioned, the entries of $A$ span a dynamic range far beyond that budget, small coefficients round to zero (up to 85\% of them in our worst configuration), and the solver proves optimality of the wrong objective: seven configurations reported certified optima up to 0.56 below the true maximum. The trigger was mundane. Designs sampled with replacement contain duplicate rows, which make $\Gamma_\D$ singular and $\mathrm{cond}(\Gamma_\D+\sigma^2I)\approx2/\sigma^2$. Three defenses are now in place. Proposition~\ref{prop:pairsum} removes the products structurally: $e^{-\theta h_i}e^{-\theta h_j}$ is a single table entry indexed by $h_i+h_j$. Lemma~\ref{lem:cert} carries a rigorous bound on the realized rounding error. And the criterion is always re-evaluated in floating point at the returned point. The third defense alone, our first instinct, repairs nothing in the search: in the failing configurations the value was already accurate at the wrong returned point.

\section{Replication details}\label{app:replication}

Random designs in Section~\ref{sec:study-proxy} are five independent draws per configuration. Greedy $k$-center uses three seeds; at one instance the three seeds span $G=0.769$ to $0.803$, so single-seed comparisons are not safe. Maximin and minimax designs are deterministic given the solver seed and carry no error bars. Coordinate exchange in Section~\ref{sec:study-proxy} reports the best restart, with a median restart-to-restart spread of 3.7\%. The study makes 1,350 geometric-versus-geometric comparisons, 135 direct-versus-best-geometric comparisons and 270 within-configuration correlation estimates; we report distributions and effect sizes rather than per-comparison tests. The same ten designs per configuration are scored at all three values of $\theta$. In Section~\ref{sec:study-exact}, CE-1 uses three greedy seeds with a 10-second cap per start; CE-10 adds ten random starts with a 10-second cap each; PE-10 uses ten random starts with a 20-second cap each. In Section~\ref{sec:study-heur} the per-start caps were 30\,s (CE-1) and 20\,s (CE-10) on the first nine configurations and 20\,s and 10\,s on the rest. The six instances with $n=7$ on 64 points were run on the cluster node with the same caps; heuristic gaps there are not directly comparable in wall-clock terms. Code and logs for Sections~\ref{sec:study-inner}--\ref{sec:study-heur} accompany this version.

\bibliographystyle{plainnat}
\bibliography{refs}
\end{document}